\documentclass[10pt,twocolumn,letterpaper]{article}
\usepackage[pagenumbers]{cvpr}
\usepackage{colortbl}
\usepackage{placeins}
\definecolor{rankbest}{RGB}{255,178,178}
\definecolor{ranksecond}{RGB}{255,238,168}

\usepackage{microtype}

\AtBeginDocument{%
  \crefname{figure}{Figure}{Figures}%
  \Crefname{figure}{Figure}{Figures}%
  \crefname{table}{Table}{Tables}%
  \Crefname{table}{Table}{Tables}%
}

\usepackage{balance}

\definecolor{cvprblue}{rgb}{0.21,0.49,0.74}
\usepackage[breaklinks,colorlinks,allcolors=cvprblue]{hyperref}
\hypersetup{
  pdftitle={Better Starts, Better Splats: Rethinking Initialization during 3D Gaussian Densification},
  pdfauthor={Yusong Qin, Lizheng Zu, Ruo Qi, Yue Cao, Linhui Dai, Yanshan Li}
}

\title{Better Starts, Better Splats:\\Rethinking Initialization during 3D Gaussian Densification}

\author{%
  Yusong Qin\textsuperscript{1}\quad
  Lizheng Zu\textsuperscript{1,*}\quad
  Ruo Qi\textsuperscript{1}\quad
  Yue Cao\textsuperscript{2}\quad
  Linhui Dai\textsuperscript{1}\quad
  Yanshan Li\textsuperscript{1}\\[0.35em]
  \textsuperscript{1}Shenzhen University\qquad
  \textsuperscript{2}Harbin Engineering University\\[0.2em]
  \textsuperscript{*} Corresponding author: \href{mailto:lizhengzu@szu.edu.cn}{\texttt{lizhengzu@szu.edu.cn}}%
}

\makeatletter
\apptocmd{\@maketitle}{\vspace*{-10pt}
\begin{minipage}{\textwidth}
\centering
\includegraphics[width=\linewidth]{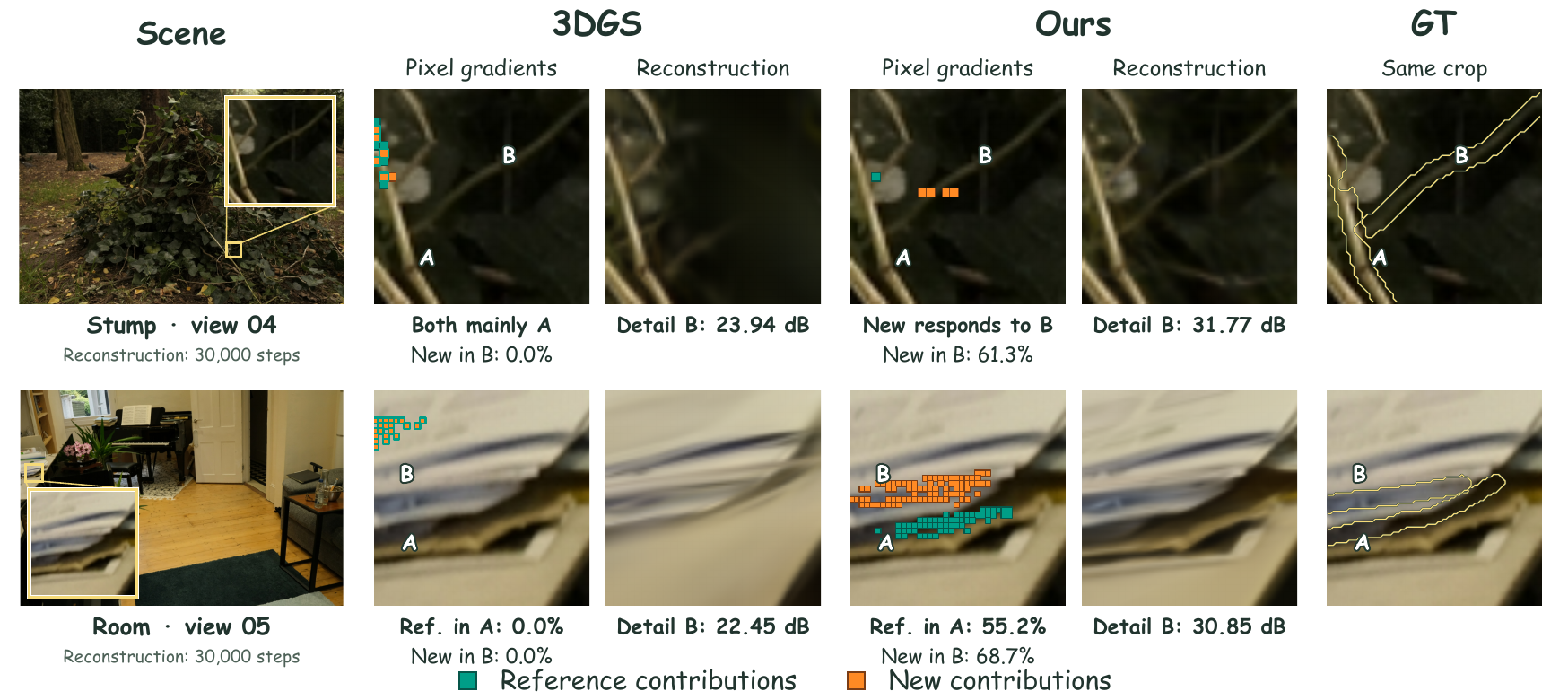}
\captionsetup{hypcap=false,skip=4pt}
\captionof{figure}{\textbf{Which details guide the added Gaussian?}
Selected native pairs in Stump and Room are observed 1,000 training iterations after placement.
Squares mark sampled pixels accounting for at least 80\% of each Gaussian's position-gradient contribution magnitude in the crop (teal for the reference, orange for the new Gaussian).
``Ref. in A'' and ``New in B'' give the respective shares from the outlined GT regions, normalized over all sampled crop pixels for each Gaussian.
Both 3DGS Gaussians respond mainly to A in Stump and to pixels above the marked paper edges in Room. With our method, detail B contributes to the new Gaussian's position gradient in both examples.
Reconstructions are shown at 30,000 iterations, with PSNR measured within B.}
\label{fig:motivation}
\end{minipage}
\par\vspace{0.4em}
}{}{}
\makeatother
\begin{document}
\maketitle
% Keep natural paragraph spacing instead of stretching it to align column bottoms.
\raggedbottom
% Abstract, related-work, and method draft. Keep the original template filenames.
\begin{abstract}
3D Gaussian Splatting (3DGS) adds Gaussians to regions that are difficult to reconstruct, yet the added Gaussians may struggle to fit local details. When their centers coincide, the same pixels can dominate the initial position gradients of a new Gaussian and its reference. Even as their centers separate, pixels on the same structure can continue to drive both updates, leaving nearby details with little influence on the new Gaussian. We call this optimization redundancy. To address this issue, we coordinate spatial initialization with subsequent position updates. We propose a Gaussian Navigator that uses the distribution of neighboring centers to estimate a locally less occupied direction and places the reference and new Gaussians apart while preserving their centroid, so that nearby details can influence their position updates. We also propose an Update Calibrator that uses each new or recycled Gaussian's position-update count since its latest initialization for Adam's bias correction. This correction reduces early position updates so each Gaussian responds to image gradients with steps matched to its optimization history. The full method achieves the highest mean PSNR among the evaluated methods on Mip-NeRF 360, Tanks \& Temples, and Deep Blending. Across 13 scenes, it reduces RGB MSE on pixels with high ground-truth luminance gradients by an average of 5.65\% over 3DGS-MCMC and 13.63\% over 3DGS. \href{https://github.com/qinqinzi779977/3DGS}{Code is available on GitHub.}
\end{abstract}

\section{Introduction}
\label{sec:intro}

3D Gaussian Splatting (3DGS) enables efficient novel-view synthesis through an explicit representation of a scene with 3D Gaussians. Its adaptive density control mechanism adds Gaussians to under-reconstructed regions during training to capture finer scene detail. Prior work has explored densification criteria, geometric guidance, reconstruction error, and control over the representation budget~\cite{chen2025dashgaussian,cheng2024gaussianpro,fan2024lightgaussian,fang2024minisplatting,mallick2024taming,rotabulo2024revising,yang2025lpm,ye2024absgs,zhang2024pixelgs,zhou2026gdags}. However, increasing the local Gaussian count does not necessarily yield a corresponding improvement in reconstruction quality. Fine branches, thin structures, and high-frequency textures can remain blurred even after repeated densification. The effectiveness of densification depends both on how many Gaussians are added and on whether the added primitives can receive complementary image evidence. When new Gaussians are placed near existing ones, can they receive distinct optimization signals that help them fit local details the existing representation struggles to capture?

In 3DGS cloning and under the default placement rule of 3DGS-MCMC~\cite{kerbl2023gaussians,kheradmand2024mcmc}, a new Gaussian starts at the center of its reference. The same pixels can then dominate both position gradients, giving the two Gaussians redundant update signals. With this \textbf{optimization redundancy}, the new Gaussian may continue to fit a structure already covered by its reference. In the Stump and Room examples in \cref{fig:motivation}, pixels in the same part of each crop still dominate both Gaussians' position gradients 1,000 iterations after cloning, while nearby detail B contributes little to the new Gaussian's position gradient.

Simply separating the two Gaussians may be insufficient to reduce this optimization redundancy. 3DGS-MCMC~\cite{kheradmand2024mcmc} uses random position perturbations to let Gaussians explore their surroundings, but these displacements do not account for the spatial distribution of nearby structures. A new Gaussian may therefore continue to move along an existing structure and receive little complementary pixel supervision. Prior work has also explored geometry-guided splitting strategies. ImprovedGS~\cite{deng2026improving} splits a Gaussian symmetrically along one of its principal axes, and SteepGS~\cite{wang2025steepgs} selects a splitting direction from a loss-derived matrix. These methods offer different approaches to spatial initialization, but how to use local neighborhood structure to guide the placement of new Gaussians remains an open question. Even when nearby details begin to influence a new Gaussian's position gradient, how far it moves at each step still depends on the optimizer. Densification typically occurs partway through training. A newly created or recycled Gaussian then begins fitting local details from its new position with a freshly reset position optimizer state. If Adam continues to use the global training step for bias correction, its initial position updates may be too large, moving the Gaussian too quickly away from positions where those details can guide it and impairing its early fit to them.

Building on these observations, we propose a Gaussian densification method that coordinates spatial initialization with subsequent position optimization to reduce optimization redundancy and improve local detail recovery. First, our \textbf{Gaussian Navigator} constructs a weighted direction matrix from the spatial distribution of Gaussians around the reference. It selects the axis with the lowest weighted alignment with neighboring directions as a geometric proxy for a locally less occupied direction. It uses this axis to place the reference and its new Gaussians jointly, giving them distinct starting positions while preserving their group centroid. Second, our \textbf{Update Calibrator} uses the number of position-optimizer updates each new Gaussian has undergone since its most recent creation or recycling for Adam's bias correction, aligning its position updates with its own optimization history.

Our contributions are as follows.
\begin{itemize}
\item We identify optimization redundancy during densification by tracing how pixels on the same local structure can continue to drive both the reference and the new Gaussian after their centers separate.
\item We propose a Gaussian Navigator that infers a locally less occupied axis from neighboring centers and uses it to orient the joint placement of the reference and its new Gaussians, preserving their centroid so that nearby details can guide the new Gaussians from distinct starting positions.
\item We propose an Update Calibrator that uses each new or recycled Gaussian's position-update count since initialization for Adam's bias correction, matching the correction to its moment estimates and moderating early position updates.
\end{itemize}

\section{Related Work}
\label{sec:related-work}

% Queue the method overview early so the two-column float appears on page 3.
\begin{figure*}[t]
    \centering
    \includegraphics[width=\textwidth]{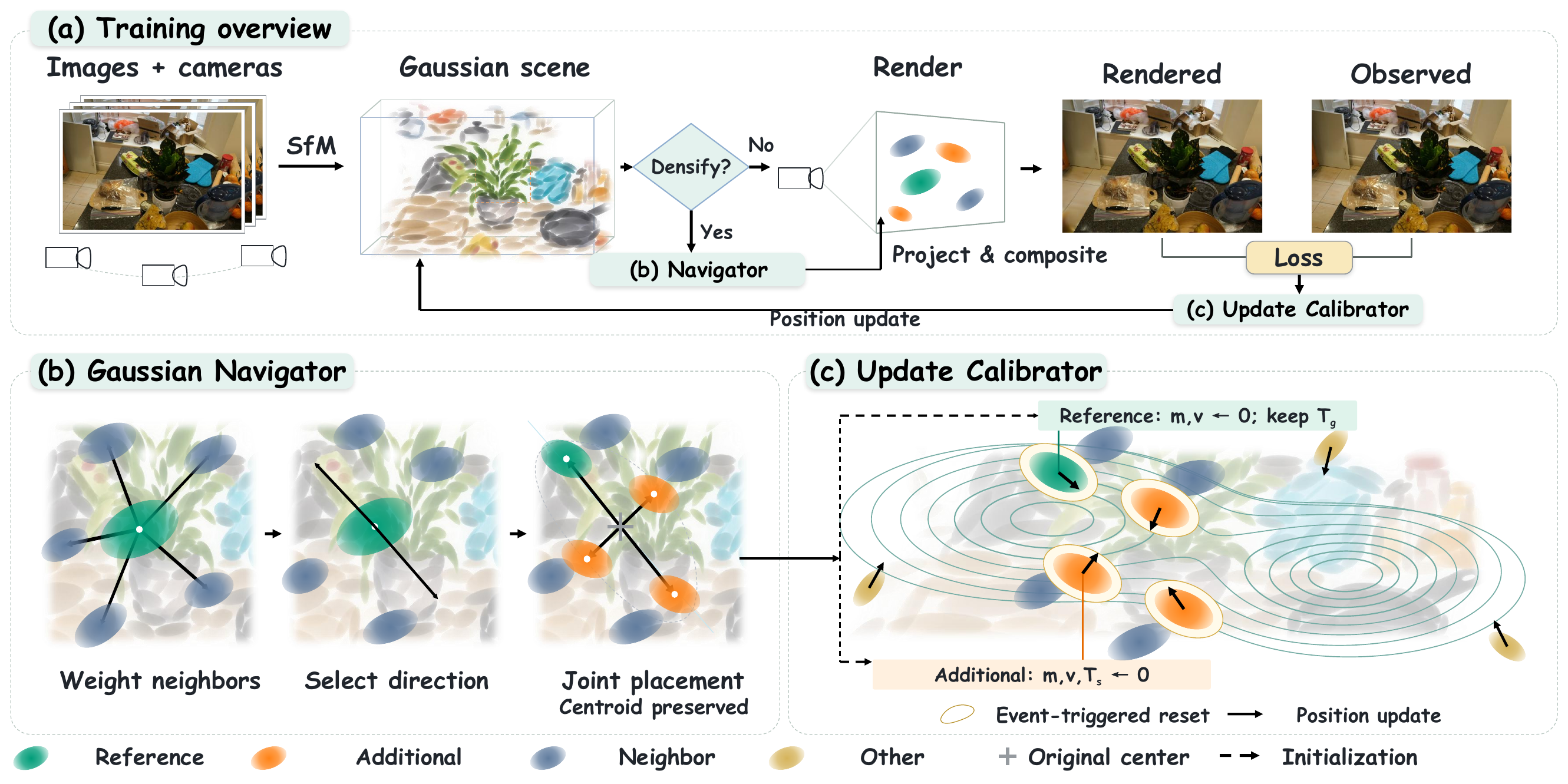}
    \caption{Overview of our method. (a) Initial spatial placement and subsequent position updates within image-supervised training. New Gaussians are supplied through creation or recycling, with existing Gaussians sampled as references. (b) The Gaussian Navigator uses neighborhood geometry to estimate a locally less occupied direction and jointly places each reference and its new Gaussians at distinct spatial starting points while preserving their mean position. (c) After placement, position-gradient moments $m,v$ (first and second moments) are reset. Bias correction uses the global training step $T_g$ for references and the number of position updates since initialization $T_s$ for new Gaussians. The scene and contour overlays are schematic.}
    \label{fig:method-overview}
\end{figure*}

\noindent\textbf{Density control and spatial initialization.}
3DGS~\cite{kerbl2023gaussians} adapts its representation through cloning, splitting, and pruning. Densification cues include pixel coverage and image-space gradients~\cite{zhang2024pixelgs,ye2024absgs,zhou2026gdags}, pixel error~\cite{rotabulo2024revising}, multi-view geometry~\cite{cheng2024gaussianpro,yang2025lpm,ren2026fastgs}, and progressive frequency regularization~\cite{zhang2024fregs}. EDGS~\cite{kotovenko2026edgs} triangulates dense correspondences to initialize the scene, and Desiatov and Sattler~\cite{desiatov2026initialization} study how initialization interacts with densification.
Placement rules determine where the added capacity starts. 3DGS-MCMC~\cite{kheradmand2024mcmc} samples references in proportion to opacity and places new or recycled Gaussians at their centers with opacity and scale compensation. Mini-Splatting2~\cite{fang2026minisplatting2} also compensates Gaussian attributes when cloning at coincident centers. ResGS~\cite{lyu2025resgs} keeps the reference Gaussian in place and samples a smaller child from its distribution. ImprovedGS~\cite{deng2026improving} places two children symmetrically along the reference Gaussian's longest axis, preserving their midpoint. SteepGS~\cite{wang2025steepgs} chooses the axis from the eigenvector associated with the smallest eigenvalue of a loss-derived splitting matrix.

\noindent\textbf{Compact representations and rendering.}
Growth budgets and resolution schedules~\cite{mallick2024taming,chen2025dashgaussian}, spatial reorganization~\cite{fang2024minisplatting}, and importance- or resolution-based pruning~\cite{fan2024lightgaussian,hanson2025pup,hanson2025speedy,papantonakis2024reducing} control representation size. GS$^2$~\cite{yang2026gs2} learns point shifts after pruning, while quantization~\cite{navaneet2024compgs} and entropy coding~\cite{chen2024hac} compress Gaussian attributes. Scaffold-GS~\cite{lu2024scaffold} predicts Gaussians from anchors, and Octree-GS~\cite{ren2025octree} selects anchor levels of detail for each view. Multi-scale representations and filtering~\cite{yan2024multiscale,yu2024mipsplatting} and approximate analytic pixel integration~\cite{liang2024analytic} address aliasing, while hierarchical sorting~\cite{radl2024stopthepop} improves view consistency.

\noindent\textbf{Exploration and optimization.}
Position perturbations in 3DGS-MCMC~\cite{kheradmand2024mcmc} and exploration through seeding~\cite{wang2026explore} allow Gaussians to reach new regions during training. Other approaches use curvature information~\cite{huang2026opt3dgs,hoellein2025lm} to update Gaussian parameters or fuse kernels~\cite{hahlbohm2026faster} to accelerate training. Relocation also affects the state carried into the next update. When 3DGS-MCMC relocates a low-opacity Gaussian to a sampled reference, it resets the reference's optimizer moments and retains those of the relocated Gaussian. We study how the placement of these centers and the update counts used for Adam's bias correction~\cite{kingma2015adam} affect their subsequent fitting.

\section{Method}
\label{sec:method}

When a new Gaussian starts at the center of its reference, the same pixels can dominate both initial position gradients.
Even when different pixels later drive the two centers, those pixels may still belong to the same local feature.
Our \emph{Gaussian Navigator} uses neighboring centers to select an expansion axis. With one new Gaussian, it separates the two centers along this axis, giving nearby details a chance to influence subsequent position updates. For larger groups, the axis orients the placement pattern.
As illustrated in \cref{fig:method-overview}, the \emph{Update Calibrator} then uses each new Gaussian's position-update count since placement to correct the bias in Adam's first- and second-moment estimates.

\subsection{Preliminaries}
\label{sec:preliminaries}

\noindent\textbf{Gaussian representation and rendering.}
We adopt the Gaussian representation and rendering model of 3DGS~\cite{kerbl2023gaussians}. Given calibrated images $\mathcal D=\{(I_r,P_r)\}_{r=1}^{M}$, where $I_r$ is an observed image and $P_r$ contains its camera parameters, we optimize a set of $N$ Gaussians $\mathcal G=\{G_i\}_{i=1}^{N}$ to reproduce the observations.
Each Gaussian is parameterized by a center $\mu_i\in\mathbb R^3$, scale $s_i\in\mathbb R_{>0}^3$, rotation matrix $R_i$, opacity $\alpha_i$, and spherical harmonic (SH) coefficients $h_i$.
Its covariance $\Sigma_i=R_i\operatorname{diag}(s_i^2)R_i^\top$ determines its shape and orientation.

For rendering, we project each Gaussian using the local affine approximation of EWA splatting~\cite{zwicker2002ewa}.
Let $\bar\mu_i$ and $\bar\Sigma_i$ denote its projected mean and covariance.
Its effective opacity at pixel $x\in\mathbb R^2$ is
\begin{equation}
\omega_i(x)=\alpha_i\exp\!\left[
-\tfrac12(x-\bar\mu_i)^\top\bar\Sigma_i^{-1}(x-\bar\mu_i)
\right].
\label{eq:projected-opacity}
\end{equation}
The renderer composites the view-dependent colors front to back using $\omega_i(x)$~\cite{kerbl2023gaussians}. Moving a center shifts its projected footprint and can change which pixels contribute to its position gradient.

\noindent\textbf{Density-control setting.}
Under the default placement rule of 3DGS-MCMC~\cite{kheradmand2024mcmc}, each newly created or recycled Gaussian starts at the center of a sampled reference Gaussian. We adopt this density-control strategy and retain its capacity control and opacity and scale compensation to study where to place the centers and how to update their positions after either operation.
At each event, we first form and place groups for low-opacity Gaussians undergoing recycling. The creation phase then samples references from the updated population and forms and places its own groups, growing the population by 5\% up to a prescribed maximum count $N_{\max}$. Recycling preserves the count and remains available after the cap is reached.
In each phase, we sample eligible references with replacement and with probabilities proportional to opacity.
We refer to each Gaussian assigned to a reference through creation or recycling as a \emph{new Gaussian}.
Each reference $G_0$ and its assigned new Gaussians $G_1,\ldots,G_{n-1}$ form a group of size $n\geq2$, where $N$ denotes the scene-wide Gaussian count.
The new Gaussians inherit the rotation and SH coefficients of $G_0$. The 3DGS-MCMC compensation rule adjusts the opacity and scales of $G_0$ according to the number of new Gaussians in the group. All group members share the adjusted values.
We denote the center, covariance, and scale of $G_0$ before initialization by $\mu$, $\Sigma$, and $s$, respectively.

\subsection{Gaussian Navigator}
\label{sec:navigator}

The Navigator weights neighbors by proximity and opacity, selects the axis least aligned with their directions in the reference's local plane, and uses this axis to place the group.

\noindent\textbf{Neighbor weighting.}
We collect candidate centers nearest to $G_0$ in Euclidean distance. To account for the shape and orientation of both Gaussians, we bound their axis scales below before forming the covariances $\widetilde\Sigma$ and $\widetilde\Sigma_j$ (see the supplement for implementation details). For a candidate centered at $\mu_j$, the symmetric distance is
\begin{equation}
d_j^2=\tfrac12(\mu_j-\mu)^\top
\left(\widetilde\Sigma^{-1}+\widetilde\Sigma_j^{-1}\right)
(\mu_j-\mu).
\label{eq:distance}
\end{equation}
We weight each candidate by its opacity and distance,
\begin{equation}
w_j=\alpha_j\exp\!\left(-\frac{d_j^2}{2}\right),
\label{eq:neighbor-weight}
\end{equation}
where $\alpha_j\in[0,1]$ is the neighbor opacity, and $\mathcal N$ contains up to $K$ highest-weight candidates satisfying $d_j<d_{\max}$.

\noindent\textbf{Expansion axis.}
We use low weighted alignment with neighbor directions as a geometric proxy for sparse coverage. We measure alignment in the normalized plane of the reference's two longest principal axes, with unit directions $b_1,b_2$ and original scales $s_1,s_2$.
For each selected neighbor $j\in\mathcal N$, we project its displacement onto these axes and normalize by scale:
\begin{equation}
z_j=
\begin{bmatrix}
b_1^\top(\mu_j-\mu)/\max(s_1,\epsilon_s)\\
b_2^\top(\mu_j-\mu)/\max(s_2,\epsilon_s)
\end{bmatrix},
\quad j\in\mathcal N.
\label{eq:local-projection}
\end{equation}
We retain $\mathcal N_*=\{j\in\mathcal N:\|z_j\|_2>\epsilon_z\}$, where $\epsilon_s,\epsilon_z>0$, and define the unit neighbor directions $e_j=z_j/\|z_j\|_2$.
Using the weights $w_j$ from \cref{eq:neighbor-weight}, we construct the weighted direction matrix
\begin{equation}
H=\sum_{j\in\mathcal N_*}w_j e_j e_j^\top.
\label{eq:direction-matrix}
\end{equation}
The expansion axis is spanned by a unit vector $u$ minimizing the weighted squared alignment,
\begin{equation}
u\in\underset{\|v\|_2=1}{\operatorname{arg\,min}}\;v^\top Hv,
\label{eq:expansion-direction}
\end{equation}
where $v^\top Hv=\sum_{j\in\mathcal N_*}w_j(v^\top e_j)^2$.
The solution $u=(u_1,u_2)^\top$ is a unit eigenvector associated with the smallest eigenvalue of $H$.
If no valid neighbor directions remain or the eigenvalues are nearly equal, we use the reference's longest principal axis, $u=(1,0)^\top$.

\noindent\textbf{Joint position assignment.}
We assign distinct centers to the group members while preserving their centroid at the reference's original center.
Each new Gaussian inherits the reference's principal axes. We multiply the original scales by a common factor $c$ determined by the reference opacity and group size $n$, giving the reference and its new Gaussians shared scales $s'_1=c s_1$ and $s'_2=c s_2$. We use these scales along $b_1,b_2$ to map $u$ and its perpendicular in the normalized plane to 3D displacements
\begin{equation}
\begin{aligned}
p&=s'_1u_1b_1+s'_2u_2b_2,\\
q&=-s'_1u_2b_1+s'_2u_1b_2.
\end{aligned}
\label{eq:expansion-vectors}
\end{equation}
With one new Gaussian, we place the reference at $\mu+\rho p$ and the new Gaussian at $\mu-\rho p$. The factor $\rho>0$ controls their separation.
For a group of size $n$, we assign offsets at uniformly spaced angles $\theta_k=2\pi k/n$ around an ellipse,
\begin{equation}
\delta_k=\rho\bigl(\cos\theta_k\,p+
                 \kappa\sin\theta_k\,q\bigr),
\quad k=0,\ldots,n-1,
\label{eq:offsets}
\end{equation}
where $\kappa>0$ controls the relative spread along $q$.
Finally, we subtract the mean offset and add the reference's original center $\mu$ to obtain the starting positions:
\begin{equation}
\mu'_k=\mu+\delta_k-\frac1n\sum_{\ell=0}^{n-1}\delta_\ell .
\label{eq:position-assignment}
\end{equation}
For positive scales and $n\geq2$, the positions are distinct and satisfy $\frac1n\sum_{k=0}^{n-1}\mu'_k=\mu$.

\subsection{Update Calibrator}
\label{sec:calibrator}

At placement, we reset Adam's first and second position moments for both the reference and its new Gaussians~\cite{kingma2015adam}.
Each newly created or recycled Gaussian starts with a local count $T_s=0$. We increment $T_s$ once per Adam step on the position parameter group, including steps when that Gaussian's position gradient is zero. Its first such step uses $T_s=1$ for bias correction.
For the reference, bias correction uses the current global training step $T_g$ even after its position moments are reset. If a Gaussian is later recycled, its local count restarts at zero. If it is selected as a reference, it uses $T_g$ from that event onward until it is recycled.

The Calibrator applies only to positions. For a new Gaussian, Adam accumulates moving averages $m_{T_s}$ and $v_{T_s}$ of the position gradient and its elementwise square, with decay factors $\beta_1$ and $\beta_2$. We correct both moments using the local count,
\begin{equation}
\widehat m_{T_s}=\frac{m_{T_s}}{1-\beta_1^{T_s}},
\qquad
\widehat v_{T_s}=\frac{v_{T_s}}{1-\beta_2^{T_s}}.
\label{eq:bias-correction}
\end{equation}
They determine the position update:
\begin{equation}
\mu\leftarrow\mu-\eta_{T_g}
\frac{\widehat m_{T_s}}{\sqrt{\widehat v_{T_s}}+\varepsilon},
\label{eq:position-update}
\end{equation}
where $\eta_{T_g}$ follows the global learning-rate schedule and $\varepsilon>0$ ensures numerical stability; the square root and division are elementwise.

\subsection{Training and Novel-View Synthesis}
\label{sec:objective}

For an observed image $I$ and its rendering $\hat I$, the objective is
\begin{equation}
\begin{aligned}
\mathcal L={}&(1-\lambda)\mathcal L_1(\hat I,I)
 +\lambda\bigl(1-\operatorname{SSIM}(\hat I,I)\bigr)\\
&+\frac{\lambda_\alpha}{N}\sum_{i=1}^{N}\alpha_i
 +\frac{\lambda_s}{3N}\sum_{i=1}^{N}\|s_i\|_1 .
\end{aligned}
\label{eq:objective}
\end{equation}
Here, $\mathcal L_1$ is the mean absolute pixel error and $\operatorname{SSIM}$ measures structural similarity~\cite{wang2004ssim}.
The last two terms penalize opacity and scale, with weights $\lambda_\alpha$ and $\lambda_s$; $\lambda$ balances the image losses.

At inference, we project the optimized Gaussians into the target view and render them by alpha compositing.

\begin{table*}[!t]
\centering
\caption{\textbf{Reconstruction quality on three benchmarks.} Red and yellow mark the best and second-best values in each column.}
\label{tab:main-results}
\small\setlength{\tabcolsep}{4pt}
\begin{tabular*}{\textwidth}{@{\extracolsep{\fill}}l*{9}{r}@{}}\toprule
& \multicolumn{3}{c}{Mip-NeRF 360} & \multicolumn{3}{c}{Tanks \& Temples} & \multicolumn{3}{c}{Deep Blending} \\
\cmidrule(lr){2-4}\cmidrule(lr){5-7}\cmidrule(lr){8-10}
Method & PSNR$\uparrow$ & SSIM$\uparrow$ & LPIPS$\downarrow$ & PSNR$\uparrow$ & SSIM$\uparrow$ & LPIPS$\downarrow$ & PSNR$\uparrow$ & SSIM$\uparrow$ & LPIPS$\downarrow$ \\\midrule
3DGS~\cite{kerbl2023gaussians} & 27.48 & 0.816 & 0.215 & 23.74 & 0.853 & 0.170 & 29.79 & 0.907 & 0.238 \\
Pixel-GS~\cite{zhang2024pixelgs} & 27.56 & 0.824 & 0.190 & 23.80 & 0.857 & \cellcolor{ranksecond}0.149 & 28.97 & 0.896 & 0.248 \\
Taming-3DGS~\cite{mallick2024taming} & 27.85 & 0.829 & 0.208 & 24.17 & 0.856 & 0.168 & 29.98 & \cellcolor{ranksecond}0.909 & \cellcolor{ranksecond}0.234 \\
Mini-Splatting~\cite{fang2024minisplatting} & 27.32 & 0.821 & 0.217 & 23.46 & 0.844 & 0.181 & \cellcolor{ranksecond}29.99 & 0.907 & 0.244 \\
Speedy-Splat~\cite{hanson2025speedy} & 26.91 & 0.781 & 0.295 & 23.38 & 0.816 & 0.242 & 29.42 & 0.898 & 0.272 \\
DashGaussian~\cite{chen2025dashgaussian} & 27.73 & 0.817 & 0.218 & 24.00 & 0.853 & 0.178 & 29.65 & 0.906 & 0.246 \\
3DGS + LPM~\cite{yang2025lpm} & 27.59 & 0.820 & 0.216 & 23.83 & 0.850 & 0.181 & 29.76 & 0.908 & 0.241 \\

3DGS-MCMC~\cite{kheradmand2024mcmc} & \cellcolor{ranksecond}28.03 & \cellcolor{ranksecond}0.835 & \cellcolor{ranksecond}0.189 & \cellcolor{ranksecond}24.51 & \cellcolor{ranksecond}0.866 & 0.162 & 29.79 & 0.904 & 0.245 \\
FastGS~\cite{ren2026fastgs} & 27.50 & 0.798 & 0.261 & 24.32 & 0.843 & 0.208 & 29.81 & 0.903 & 0.268 \\
Faster-GS~\cite{hahlbohm2026faster} & 27.58 & 0.819 & 0.212 & 23.53 & 0.852 & 0.168 & 29.82 & 0.908 & 0.235 \\
GDAGS~\cite{zhou2026gdags} & 27.42 & 0.823 & 0.192 & 23.50 & 0.849 & 0.172 & 29.90 & 0.908 & \cellcolor{rankbest}\textbf{0.232} \\
Ours & \cellcolor{rankbest}\textbf{28.31} & \cellcolor{rankbest}\textbf{0.840} & \cellcolor{rankbest}\textbf{0.181} & \cellcolor{rankbest}\textbf{24.80} & \cellcolor{rankbest}\textbf{0.874} & \cellcolor{rankbest}\textbf{0.147} & \cellcolor{rankbest}\textbf{30.34} & \cellcolor{rankbest}\textbf{0.915} & 0.241 \\
\bottomrule\end{tabular*}
\end{table*}

\section{Experiments}
\label{sec:experiments}
\setcounter{dbltopnumber}{3}
\setlength{\dblfloatsep}{6pt plus 2pt minus 2pt}
\setlength{\dbltextfloatsep}{8pt plus 2pt minus 2pt}
\setlength{\textfloatsep}{8pt plus 2pt minus 2pt}
\setlength{\abovecaptionskip}{4pt}

\subsection{Experimental Setup}
\label{sec:setup}
\noindent\textbf{Implementation details.}
We train for 30,000 iterations with 3DGS-MCMC reference sampling and attribute compensation~\cite{kheradmand2024mcmc}. Density control runs every 100 iterations from 600 through 24,900, using $K=8$ neighbors and expansion magnitude $\rho=0.5$.

\noindent\textbf{Datasets and metrics.}
We evaluate on 13 real-world scenes across three benchmarks: all nine scenes from Mip-NeRF 360~\cite{barron2022mipnerf360}, Truck and Train from Tanks \& Temples~\cite{knapitsch2017tanks}, and Dr Johnson and Playroom from Deep Blending~\cite{hedman2018deep}.
For each scene, we reserve every eighth image for testing and use the remaining images for training.
Following 3DGS-MCMC, we downsample Mip-NeRF 360 images by a factor of four for outdoor scenes and two for indoor scenes, and use the original resolutions for Tanks \& Temples and Deep Blending.
We report PSNR, SSIM~\cite{wang2004ssim}, and LPIPS~\cite{zhang2018lpips} on the held-out views.

\begin{figure*}[!t]
\centering
\includegraphics[width=\textwidth]{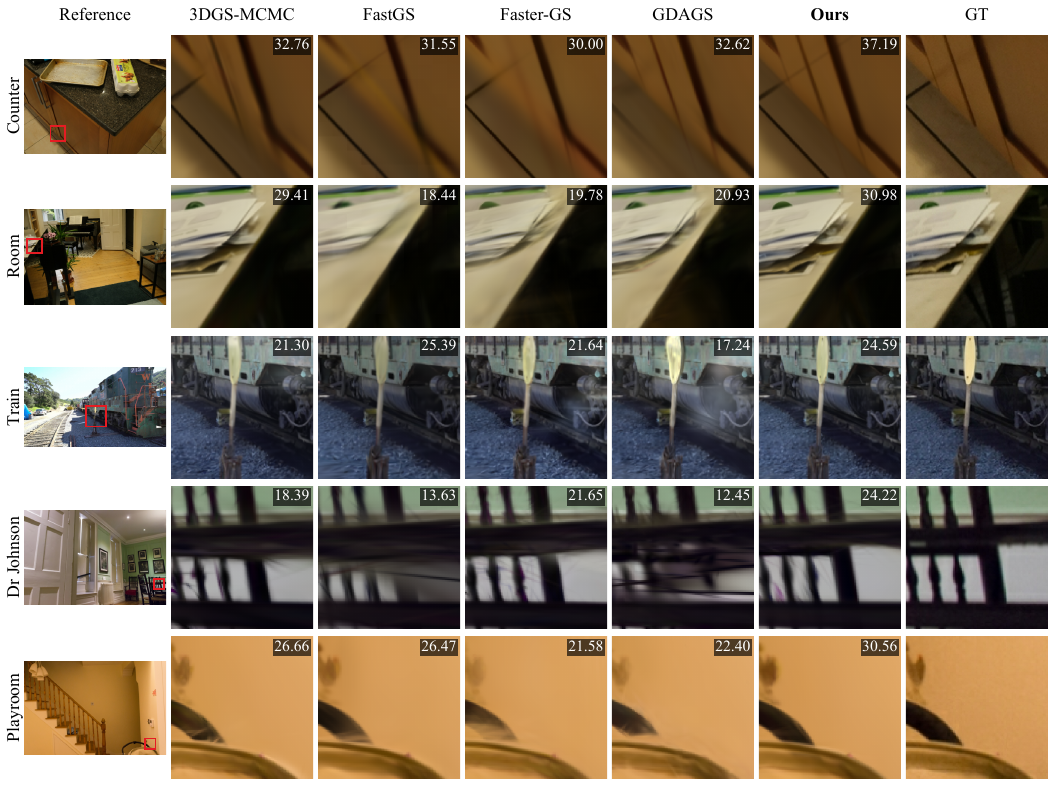}
\caption{\textbf{Qualitative comparison of local structure recovery.} Test-view renderings after 30,000 iterations. The left column shows the reference image and crop location. The remaining columns show the same crop across methods. Numbers denote crop PSNR (dB, $\uparrow$).}
\label{fig:qualitative-main}
\end{figure*}

\subsection{Main Results}
\label{sec:main-results}
\noindent\textbf{Quantitative results.}
As shown in \cref{tab:main-results}, our method achieves the highest PSNR on all three benchmarks, exceeding 3DGS-MCMC by 0.28, 0.30, and 0.56\,dB, respectively. SSIM also improves on all three, most on Deep Blending (0.904 to 0.915). LPIPS is lowest on Mip-NeRF 360 and Tanks \& Temples. On Deep Blending, GDAGS reaches 0.232 and ours 0.241.

\noindent\textbf{Recovery of fine detail.}
In \cref{fig:qualitative-main}, our method resolves the diagonal cabinet lines in Counter and the overlapping sheet edges in Room. Crop PSNR rises from 32.76 to 37.19\,dB and from 29.41 to 30.98\,dB, respectively, over 3DGS-MCMC.
To evaluate detail recovery beyond these crops, we measure RGB reconstruction error on pixels whose ground-truth luminance-gradient magnitude exceeds the 80th percentile in each test view.
\Cref{tab:detail-mse} reports mean per-scene reductions of 5.65\% relative to 3DGS-MCMC and 13.63\% relative to 3DGS across 378 test views. Compared with 3DGS-MCMC, error falls in 12 of 13 scenes and rises by 0.34\% in Stump.

\begin{table}[!t]
\centering
\caption{\textbf{Reconstruction error on high-gradient pixels.} MCMC denotes 3DGS-MCMC. We average test-view MSE within each scene and report scene means. Reductions are computed per scene against each baseline before averaging.}
\label{tab:detail-mse}
\small\setlength{\tabcolsep}{2pt}
\begin{tabular*}{\columnwidth}{@{\extracolsep{\fill}}lrrrrr@{}}\toprule
 & \multicolumn{3}{c}{RGB MSE ($\times 10^{-3}$) $\downarrow$} & \multicolumn{2}{c}{Reduction (\%)} \\
\cmidrule(lr){2-4}\cmidrule(lr){5-6}
Dataset & 3DGS & MCMC & Ours & vs.\ 3DGS & vs.\ MCMC \\
\midrule
Mip-NeRF 360 & 6.662 & \cellcolor{ranksecond}6.008 & \cellcolor{rankbest}\textbf{5.867} & 13.36 & 4.44 \\
Tanks \& Temples & 11.446 & \cellcolor{ranksecond}10.173 & \cellcolor{rankbest}\textbf{9.467} & 16.99 & 6.44 \\
Deep Blending & 2.921 & \cellcolor{ranksecond}2.882 & \cellcolor{rankbest}\textbf{2.601} & 11.44 & 10.28 \\
\midrule
All scenes & 6.823 & \cellcolor{ranksecond}6.168 & \cellcolor{rankbest}\textbf{5.919} & 13.63 & 5.65 \\
\bottomrule\end{tabular*}
\end{table}

\begin{table}[!t]
\centering
\caption{\textbf{Contributions of the Navigator and Calibrator.} All variants use the same opacity learning-rate schedule. Ranks use unrounded means.}
\label{tab:ablation}
\small\setlength{\tabcolsep}{3pt}
\begin{tabular*}{\columnwidth}{@{\extracolsep{\fill}}ccrrr@{}}\toprule
Navigator & Calibrator & PSNR$\uparrow$ & SSIM$\uparrow$ & LPIPS$\downarrow$ \\
\midrule\multicolumn{5}{l}{\emph{Mip-NeRF 360}} \\
$\times$ & $\times$ & 28.24 & 0.838 & 0.185 \\
$\checkmark$ & $\times$ & \cellcolor{ranksecond}28.26 & \cellcolor{ranksecond}0.839 & \cellcolor{ranksecond}0.181 \\
$\times$ & $\checkmark$ & 28.24 & 0.838 & 0.185 \\
$\checkmark$ & $\checkmark$ & \cellcolor{rankbest}\textbf{28.31} & \cellcolor{rankbest}\textbf{0.840} & \cellcolor{rankbest}\textbf{0.181} \\
\midrule\multicolumn{5}{l}{\emph{Tanks \& Temples}} \\
$\times$ & $\times$ & 24.58 & 0.868 & 0.157 \\
$\checkmark$ & $\times$ & \cellcolor{rankbest}\textbf{24.82} & \cellcolor{ranksecond}0.872 & \cellcolor{ranksecond}0.151 \\
$\times$ & $\checkmark$ & 24.58 & 0.869 & 0.154 \\
$\checkmark$ & $\checkmark$ & \cellcolor{ranksecond}24.80 & \cellcolor{rankbest}\textbf{0.874} & \cellcolor{rankbest}\textbf{0.147} \\
\midrule\multicolumn{5}{l}{\emph{Deep Blending}} \\
$\times$ & $\times$ & 29.67 & 0.910 & 0.249 \\
$\checkmark$ & $\times$ & \cellcolor{ranksecond}30.25 & \cellcolor{ranksecond}0.915 & \cellcolor{rankbest}\textbf{0.241} \\
$\times$ & $\checkmark$ & 30.14 & 0.913 & 0.245 \\
$\checkmark$ & $\checkmark$ & \cellcolor{rankbest}\textbf{30.34} & \cellcolor{rankbest}\textbf{0.915} & \cellcolor{ranksecond}0.241 \\
\bottomrule\end{tabular*}
\end{table}

\subsection{Ablation Study}
\label{sec:ablations}

\noindent\textbf{Gaussian Navigator.}
As shown in \cref{tab:ablation}, adding the Navigator with the Calibrator active improves PSNR, SSIM, and LPIPS on all three benchmarks.
The real-scene examples in \cref{fig:motivation} show the new Gaussian receiving contributions from a neighboring detail 1,000 training iterations after placement.
We quantify which pixels drive each center at initialization in \cref{tab:gradient-overlap} and compare neighborhood-guided and random placement in \cref{tab:axis-control}.

\noindent\textbf{Choice of expansion axis.}
We compare the Navigator axis with a random in-plane orientation. The random control rigidly rotates each group's offsets, preserving each member's displacement length and the group centroid. Both variants use the same Calibrator and train for 30,000 iterations. Navigator yields higher final PSNR in 12 of 13 scenes (\cref{tab:axis-control}).

\begin{table}[!t]
\centering
\caption{\textbf{Placement at matched offset magnitudes.} Values are dataset means. Red and yellow indicate the best and second-best values, respectively.}
\label{tab:axis-control}
\small\setlength{\tabcolsep}{2pt}
\begin{tabular*}{\linewidth}{@{\extracolsep{\fill}}llrrr@{}}\toprule
Dataset & Axis & PSNR$\uparrow$ & SSIM$\uparrow$ & LPIPS$\downarrow$\\
\midrule Mip-NeRF 360 & Random & \cellcolor{ranksecond}28.19 & \cellcolor{ranksecond}0.837 & \cellcolor{ranksecond}0.186 \\
 & Navigator & \cellcolor{rankbest}\textbf{28.31} & \cellcolor{rankbest}\textbf{0.840} & \cellcolor{rankbest}\textbf{0.181} \\
\midrule Tanks \& Temples & Random & \cellcolor{ranksecond}24.61 & \cellcolor{ranksecond}0.870 & \cellcolor{ranksecond}0.152 \\
 & Navigator & \cellcolor{rankbest}\textbf{24.80} & \cellcolor{rankbest}\textbf{0.874} & \cellcolor{rankbest}\textbf{0.147} \\
\midrule Deep Blending & Random & \cellcolor{ranksecond}29.97 & \cellcolor{ranksecond}0.911 & \cellcolor{ranksecond}0.249 \\
 & Navigator & \cellcolor{rankbest}\textbf{30.34} & \cellcolor{rankbest}\textbf{0.915} & \cellcolor{rankbest}\textbf{0.241} \\
\bottomrule\end{tabular*}
\end{table}

\noindent\textbf{Update Calibrator.}
With Navigator placement enabled, adding the Calibrator raises PSNR after 30,000 iterations by 0.05\,dB on Mip-NeRF 360 and 0.09\,dB on Deep Blending (\cref{tab:ablation}). On Tanks \& Temples, PSNR falls by 0.02\,dB, SSIM rises from 0.872 to 0.874, and LPIPS falls from 0.151 to 0.147. On Deep Blending, LPIPS rises slightly from 0.2405 to 0.2411.

Keeping local counts for new Gaussians, we vary the count for their references. Retaining the global count for references gives 0.01, 0.16, and 0.11\,dB higher final PSNR than restarting their count on Mip-NeRF 360, Tanks \& Temples, and Deep Blending, respectively. We also compare local counting with multiplying each new Gaussian's global-count Adam update by $1/\sqrt{10}$. Relative to fixed scaling, local counting gives 0.03\,dB higher mean PSNR on Bicycle and Room, 0.01\,dB lower on Truck and Train, and 0.13\,dB higher on Dr Johnson and Playroom.

\subsection{Early Fitting after Densification}
\label{sec:early-fitting}
To test how placement and update calibration affect early fitting, we replay one Gaussian creation event and one relocation event at iteration 3,000 in each of three scenes: Bicycle, Room, and Truck. For each event, all four configurations start from the same state, use the same reference Gaussians, and follow the same sequence of 50 update views. We evaluate local RGB MSE on four training views held out from replay, measuring error within the image regions covered by the reference Gaussians before the event.

\begin{table}[!t]
\centering
\caption{\textbf{Early fitting after densification.} Each row compares four variants on the same pixels after 50 updates from the same event.}
\label{tab:early-fitting}
\small\setlength{\tabcolsep}{2pt}
\begin{tabular*}{\columnwidth}{@{\extracolsep{\fill}}lrrrr@{}}\toprule
 & \multicolumn{4}{c}{Local RGB MSE ($\times 10^{-3}$, $\downarrow$)} \\
\cmidrule(l){2-5}
Scene & Neither & Nav. only & Cal. only & Both \\
\midrule\multicolumn{5}{l}{\emph{Creation}} \\
Bicycle & 21.099 & 21.055 & \cellcolor{ranksecond}20.984 & \cellcolor{rankbest}\textbf{20.952} \\
Room & 2.007 & 1.987 & \cellcolor{rankbest}\textbf{1.933} & \cellcolor{ranksecond}1.937 \\
Truck & 5.307 & 5.341 & \cellcolor{rankbest}\textbf{5.209} & \cellcolor{ranksecond}5.213 \\
\midrule\multicolumn{5}{l}{\emph{Relocation}} \\
Bicycle & 20.659 & 20.625 & \cellcolor{ranksecond}20.529 & \cellcolor{rankbest}\textbf{20.498} \\
Room & 1.970 & 1.945 & \cellcolor{ranksecond}1.877 & \cellcolor{rankbest}\textbf{1.855} \\
Truck & 5.145 & 5.137 & \cellcolor{ranksecond}5.015 & \cellcolor{rankbest}\textbf{4.992} \\
\bottomrule\end{tabular*}
\end{table}

With Navigator placement fixed, local counting lowers local RGB MSE after 50 updates in all six events, by 2.24\% on average (\cref{tab:early-fitting}). The full method gives the lowest error in all three relocation events and in the Bicycle creation event. For creation in Room and Truck, the Calibrator alone gives slightly lower error than the full method, by $0.004\times10^{-3}$ in each case.

\begin{figure}[t]
\centering
\includegraphics[width=\linewidth]{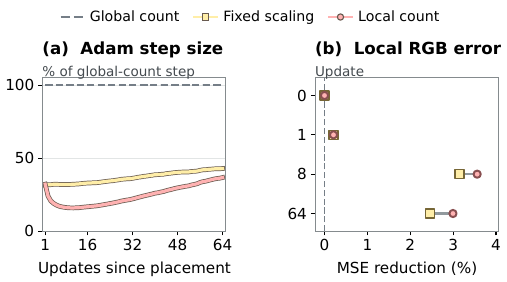}
\caption{\textbf{Position updates after densification.} Using the same earlier placement implementation across 18 paired events, we compare global counting, global counting with fixed $1/\sqrt{10}$ scaling, and local counting. (a) Mean receiver displacement from Adam before noise injection. (b) Reduction in local RGB MSE on four training views. Both panels normalize within each event to global counting before averaging.}
\label{fig:calibrator-trajectory}
\end{figure}

To distinguish the effect of a smaller first step from that of adjusting subsequent steps, we compare global counting, fixed scaling, and local counting in 18 paired replays (\cref{fig:calibrator-trajectory}). Fixed scaling and local counting give similar initial displacements, at 31.6\% and 32.2\% of the global-count step, respectively. After 64 updates, local counting yields lower local RGB MSE than global counting in 17 of 18 events and lower error than fixed scaling in 15 of 18 events. The mean relative reduction over fixed scaling is 0.55\%.

\begin{figure}[!t]
\centering
\includegraphics[trim=13bp 8bp 2bp 5bp,clip,width=\linewidth]{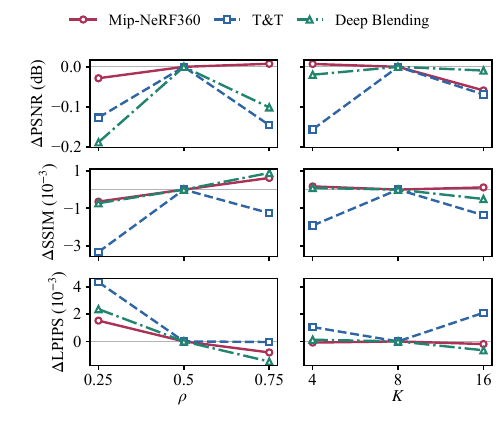}
\caption{\textbf{Sensitivity to expansion magnitude and neighborhood size.} Each curve shows a dataset mean over all its scenes, relative to $\rho=0.5$, $K=8$. Each sweep varies one parameter at a time.}
\label{fig:sensitivity}
\end{figure}

\subsection{Hyperparameter Sensitivity}
\label{sec:sensitivity}
\Cref{fig:sensitivity} shows how reconstruction quality changes as we vary $\rho$ and $K$ separately over all 13 scenes. Reducing $\rho$ from 0.5 to 0.25 degrades all three metrics on every benchmark. At $\rho=0.75$, Deep Blending gains in SSIM and LPIPS, but PSNR on both Deep Blending and Tanks \& Temples peaks at 0.5. With $\rho=0.5$, $K=8$ gives the best results on Tanks \& Temples and the highest PSNR on Deep Blending. On Mip-NeRF 360, $K=4$ and $K=8$ perform similarly, with no consistent gain at $K=16$ across benchmarks.

\begin{table}[!t]
\centering
\caption{\textbf{Pixel-wise position-gradient overlap at initialization.} Each scene mean covers 128 paired observations (32 reference--new Gaussian pairs per test view, four views). Long axis uses the longest principal axis of the reference Gaussian.}
\label{tab:gradient-overlap}
\small\setlength{\tabcolsep}{2pt}
\begin{tabular*}{\columnwidth}{@{\extracolsep{\fill}}lrrrr@{}}
\toprule
Scene & Coincident & Random & Long axis & Navigator \\
\midrule
Room    & 0.99994 & 0.48494 & 0.65206 & 0.59382 \\
Bicycle & 0.99997 & 0.48921 & 0.66576 & 0.60924 \\
\bottomrule
\end{tabular*}
\end{table}

\balance
\subsection{Pixel-wise Position-Gradient Overlap}
\label{sec:gradient-overlap}
At iteration 3,000, we assign one new Gaussian to each selected clone-eligible reference. We sample pairs visible under coincident placement and evaluate them in all four layouts before any update. All layouts share non-position attributes. The random and long-axis controls rotate each Navigator pair in-plane about its centroid, preserving its separation. For each layout's rendered image $\hat I$ and photometric loss $L_{\rm photo}$, pixel $x$ contributes $g_i(x)=(\partial\hat I(x)/\partial\mu_i)^\top(\partial L_{\rm photo}/\partial\hat I(x))$ to center $i$'s gradient. We normalize magnitudes as $p_i(x)=\|g_i(x)\|_2/\sum_y\|g_i(y)\|_2$. Overlap $\sum_x\min(p_{\rm ref}(x),p_{\rm new}(x))$ equals one when the pixel shares match. In both scenes, all three displaced layouts reduce mean overlap from nearly one (\cref{tab:gradient-overlap}). Random placement gives the lowest overlap, followed by Navigator and long-axis placement. Yet Navigator exceeds random placement in final PSNR by 0.17\,dB in Room and 0.16\,dB in Bicycle.

\subsection{Final Gaussian Count}
\Cref{tab:final-count} shows that our method uses fewer Gaussians on average than 3DGS-MCMC on all three benchmarks. The reduction ranges from 1.4\% on Mip-NeRF 360 to 9.5\% on Deep Blending. FastGS produces the smallest models.

\noindent\begin{minipage}{\columnwidth}
\centering
\captionof{table}{\textbf{Final Gaussian count} (millions, $\downarrow$). Counts are averaged over scenes within each benchmark.}
\label{tab:final-count}\renewcommand{\arraystretch}{1.40}
\small\setlength{\tabcolsep}{2pt}
\begin{tabular*}{\linewidth}{@{\extracolsep{\fill}}lrrr@{}}\toprule
Method & Mip-NeRF 360 & T\&T & Deep Blending\\
\midrule
3DGS & 2.73 & 1.57 & 2.48\\
3DGS-MCMC & 2.90 & 1.00 & 1.00\\
FastGS & \cellcolor{rankbest}\textbf{0.38} & \cellcolor{rankbest}\textbf{0.24} & \cellcolor{rankbest}\textbf{0.22}\\
Faster-GS & \cellcolor{ranksecond}2.69 & 1.54 & 2.57\\
GDAGS & 3.04 & 1.35 & 2.04\\
Ours & 2.86 & \cellcolor{ranksecond}0.98 & \cellcolor{ranksecond}0.90\\
\bottomrule\end{tabular*}
\end{minipage}
\par\medskip

\section{Conclusion}
\label{sec:conclusion}
We identify a source of optimization redundancy in 3DGS densification: when a new Gaussian starts at its reference's center, nearly the same pixels can drive both position updates. Our Gaussian Navigator uses neighboring centers to place the Gaussians apart so they can receive complementary image evidence. Our Update Calibrator uses each new or recycled Gaussian's own update count to moderate its early position updates. Together, these changes improve mean PSNR and reduce RGB error on high-gradient pixels across all three benchmarks. The Navigator estimates local occupancy from Gaussian centers. A gap between centers may lie along an undersampled surface or extend beyond its boundary into empty space. The center distribution alone cannot distinguish these cases. Even when the new Gaussian stays near a surface, its position can receive little guidance if that region is occluded in the training views. The Calibrator can moderate the resulting updates, but it cannot supply the missing image evidence.

\section*{LLM Usage Statement}
During the preparation of this manuscript, the authors used ChatGPT to improve the language, grammar, and readability of the manuscript. The authors reviewed and edited all AI-assisted output and take full responsibility for the accuracy, originality, and integrity of the final manuscript.

\label{main-body-end}
\clearpage
{
    \small
    \bibliographystyle{ieeenat_fullname}
    \bibliography{main}
}

% Append the ten pages of the original, cleaned 17528 supplement.
\onecolumn
\pdfbookmark[0]{Supplementary Material}{supplementary}
\newcount\supplementpage
\supplementpage=1
\loop
  \AddToHookNext{shipout/background}{%
    \put(0,-\paperheight){%
      \includegraphics[page=\the\supplementpage,width=\paperwidth]{figures/supplementary-material.pdf}}}
  \thispagestyle{plain}
  \null\newpage
  \advance\supplementpage by 1
\ifnum\supplementpage<11
\repeat

\end{document}